\documentclass[11pt,a4paper]{article}
\usepackage[left=24mm,right=24mm,top=21mm,bottom=23mm,footskip=11mm]{geometry}
\usepackage[hidelinks]{hyperref}
\usepackage{microtype}
\usepackage{graphicx}
\usepackage{xcolor}
\makeatletter
\renewcommand{\@maketitle}{\begingroup\centering
  {\LARGE\bfseries \@title\par}\vspace{9pt}
  {\normalsize\begin{tabular}{c}\@author\end{tabular}\par}
  \endgroup\vspace{8pt}}
\makeatother
\title{HandoffSelect: External Skill Retrieval and\\World-Model-Guided Selection for Robotic Manipulation}
\author{Haoyuan Hu\\{\small Institute of Automation, Chinese Academy of Sciences}\\{\small\texttt{huhaoyuan2025@ia.ac.cn}}}
\date{}
\begin{document}
\maketitle
\begin{abstract}
When a robot agent reviews its execution history, it may find that its existing skills cannot meet a task requirement. It can import established skills from the web to fill the gap. As the library grows, however, several skills may serve the same purpose, leaving the agent to decide which one suits the scene. We introduce HandoffSelect to address this choice. An outer agent retrieves, adapts, and tests external skills when it identifies a capability gap. An inner agent reads descriptions of competing skills from memory and uses an action-conditioned world model to generate video previews of their proposed actions. It compares the states these actions would leave for the next skill. In egg placement, for example, the arm can grasp the egg securely and still strike the holder lid as it moves. The agent can inspect the previews for this risk before selecting a skill. With online world-model selection, HandoffSelect averaged 60.5 points across ten simulated RoboDojo egg-holder layouts. In a separate evaluation, specializing a RoboJEPA-based prediction head for lid contact increased the number of windows with warnings before lid motion from 15/20 to 18/20. Average precision rose from 0.141 to 0.188, while the background false-alarm rate rose from 24.5\% to 28.8\%.
\end{abstract}
\section{Introduction}

Consider an egg the robot has just grasped. The grasp itself succeeds, but the agent plans the next motion without regard to obstacles, so the arm collides with something nearby and the egg falls. Once the egg has fallen, changing the grasp means backing the arm off and picking the egg up again, which restarts the attempt. Before picking up the egg, the robot therefore needs to consider how it will place it in the holder. Two grasps may both hold the egg securely, but if one would cause the gripper to hit the lid on the way to the slot, the robot should choose the other.

\begin{figure}[htbp]
\centering
\includegraphics[width=\linewidth]{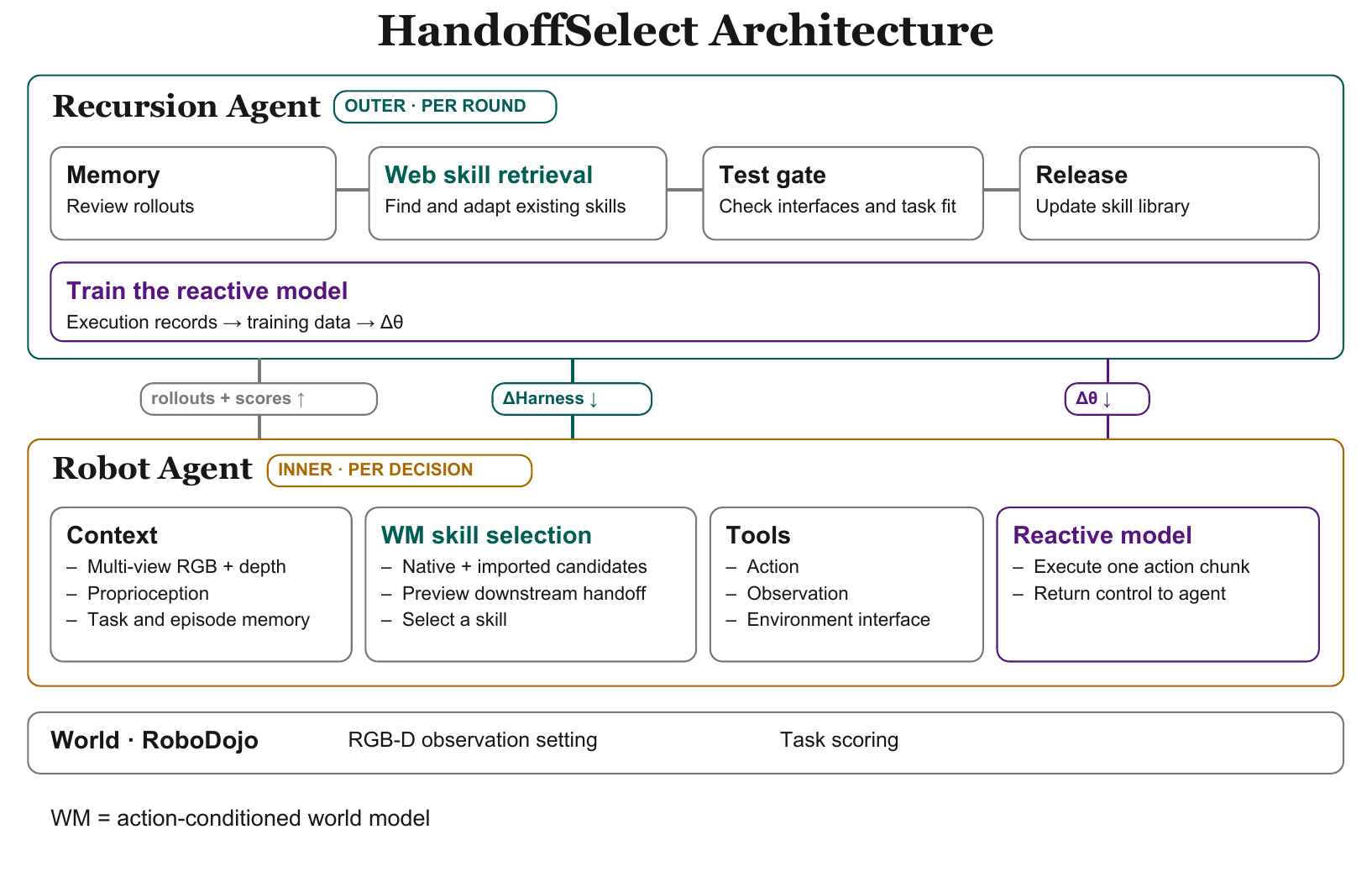}
\caption{HandoffSelect architecture, adapted from the two-layer organization of WorldScape R$^2$SI~\cite{r2si}. The outer agent retrieves and tests external skills. The inner agent uses RGB-D observations and a world model to select a skill based on its predicted handoff to the next controller.}
\label{fig:handoffselect}
\end{figure}

We build on the division of work in WorldScape R$^2$SI. Its Robot Agent acts from observations and episode memory. Its Recursion Agent reviews execution records, revises skills, and tests updates before release. The base system can also train a reactive model that executes one action chunk per call \cite{r2si}. Figure~\ref{fig:handoffselect} shows the resulting architecture.

\textbf{Contributions.}
\begin{enumerate}
\setlength{\itemsep}{2pt}
\item When execution records reveal a gap in the skill library, the outer agent retrieves an implementation from a public repository, adapts its inputs and outputs, and adds it to the library after replay tests.
\item When several skills can perform the current action, the inner agent uses their descriptions in memory and video previews from a world model to choose a skill that leaves the robot able to complete the next step. For example, it can check whether a grasp leaves room for the fingers to withdraw after placement.
\item We evaluated the full system with online skill selection on ten simulated egg-holder layouts, where it averaged 60.5 points.
\end{enumerate}

\section{Related work}

Agentic skill discovery already includes searching for, installing, and testing external models \cite{wang}. STAP coordinates the geometric dependencies of successive skills using skill value functions and predicted future states \cite{stap}. Mao et al. learn reusable manipulation strategies from a demonstration followed by practice \cite{mao}. TapSampling trains a verifier to rank candidate actions by predicted task progress \cite{tap}. These works establish much of the case for looking ahead. We study a narrower setting: the imported skill is frozen, its proposals are accessible, and the downstream controller stays fixed. Our question is whether a demonstration can guide the choice of a few paired trials that distinguish competing explanations of a failed handoff. A generic progress predictor and a generic active trial selector are both relevant comparisons.

\section{Acquiring a skill and making candidates comparable}

The outer agent starts from a failed capability request, such as obtaining more than one reachable grasp from the available camera views. It searches public repositories for a maintained implementation with documented inputs, a runnable example, usable weights where required, and terms compatible with the intended use, and it records the source revision, the expected sensors, and the supported robot embodiment. A segmentation model supplies masks and a grasp generator supplies poses. A skill adapter keeps the two distinct, so that an implementation requiring depth cannot silently be fed simulator depth in an RGB-only evaluation.

The adapter declares the coordinate frame, units, gripper convention, and whether a command is an absolute pose or an increment. A fixed planner converts each proposed pose into a timed action sequence and checks reachability and actuator limits. This conversion matters because a world model trained on incremental end-effector actions cannot evaluate an absolute target pose without knowing how the controller will approach it. Before release, the outer agent replays interface tests on held-out development scenes and records failures. At deployment, the native skill joins the comparison as a candidate whenever it exposes a compatible proposal.

\section{Testing a handoff condition}

Let $s$ denote a simulator snapshot, $a$ a feasible proposal of the current skill, and $g$ the frozen downstream controller. Write $Y(s,a;g)=1$ when execution completes both skills within the task budget. Let $G(s,a)$ separately record completion of the first skill. The agent sees only images and proprioception. The evaluator, in contrast, can restore $s$ and run both branches from the same state. Our primary outcome is $Y$ over all attempts. The subset in which both actions have $G=1$ but differ in $Y$ isolates the decisions that grasp success alone cannot resolve.

We call an observable quantity at the handoff, together with the direction in which we expect it to affect the outcome, a handoff condition. To find candidates, we locate the transition in a successful demonstration through the skill call trace or a marked boundary, then propose quantities that can be measured there. For the example above, these might be the clearance between the egg and the nearest obstacle along the withdrawal direction, together with the tilt of the egg within the gripper. A single demonstration supplies neither a necessary condition nor a reliable threshold. We therefore restrict hypotheses to directed features whose values can be estimated from deployment observations and candidate poses, and we discard hypotheses whose features cannot be measured. If the demonstration lacks a reliable boundary, we treat a manual annotation as an input.

Trials are chosen where the hypotheses make different predictions about the outcome. One concrete rule gives every hypothesis an initial weight of one. For a candidate pair it sums the weights voting for each branch, ignoring ties, and selects the pair whose smaller vote total is largest, which favors a trial able to challenge a substantial share of the remaining hypotheses. The same scene is restored, and both actions run with the same downstream controller while $G$ and $Y$ are recorded. When both grasps succeed and only one placement succeeds, the weights of hypotheses that favored the losing branch are halved. Equal outcomes leave the weights unchanged. The halving factor is a design choice to tune on development layouts. Trials are capped by a fixed budget and repeated across seeds. If no pair splits the votes, trial acquisition stops and the unresolved hypotheses are kept explicit.

\section{When to ask the world model}

The robot can execute only one grasp. Suppose two grasps both hold the egg securely. The first aligns the egg more closely with the slot, while the second leaves more room for the fingers to withdraw. The agent ranks the grasps using the condition weights from the previous section and breaks ties using the grasp generator's original ranking. If all conditions favor the same grasp, it executes one action chunk and observes the scene again. It calls the world model only when the conditions favor different grasps among the top two and the preview budget allows another comparison.

The world model takes recent camera observations, the robot state, and the actions for each grasp as input and generates a video for each candidate. The comparison follows the placement through release: would the gripper hit the lid on the way to the slot, and could the fingers withdraw afterward? If the placement controller can read the predicted observations and state, the same controller drives both previews until withdrawal or a common time limit. If the model accepts only a fixed action sequence, the agent transforms a recorded placement sequence into each grasp frame and replays it. We mark these previews as open loop because the controller cannot correct its motion from visual feedback. That limitation can itself cause a preview to fail.

A fixed checker evaluates the event in each video. The agent changes its choice on the strength of a preview only if, in independent calibration trials, the checker ranked alternatives for that type of event above chance under a prespecified confidence criterion. If the lid hides the fingertips and contact is unclear, the agent keeps its original choice or requests another view when available. It logs the choice before and after the preview, the number of calls, and the time they took. Actual execution determines whether the egg settled in the holder.

\section{Evaluation protocol and failure analysis}

We start with a single egg and holder, then vary holder orientation, camera pose, and grasp implementation. A second handoff, such as grasping before insertion, is reserved as a transfer test. Data are split by layout before action pairs are generated, so that branches from the same snapshot stay together. Every handoff comparison receives the same demonstration, candidate sets, and downstream controller. Feature extraction, hypothesis weights, the preview verifier, and its abstention rule are frozen before test. Access to a demonstration is reported as a separate condition rather than folded into the benchmark's native observation setting, and a one-demonstration variant is listed separately.

We vary one decision at a time. For skill acquisition, we hold the handoff rule fixed and compare the native skill library with the augmented one. For condition discovery, we match random pairs, generic uncertainty sampling, and the disagreement rule on the number of executed branches, and we remove the demonstration once to measure its effect on the calibration curve. For deployment, we compare the native ranking, a clearance heuristic, a direct progress verifier, preview at every handoff, and selective preview, reporting success against both call budget and elapsed inference time. Selective preview also faces a cheap rule that spends the same budget only when the native scores are close.

End-to-end success over all initiated trials is the primary metric, reported with its numerator and denominator. Diagnostics are grasp success, placement success conditional on a grasp, abstention frequency, and action-pair ranking accuracy. On independently executed paired branches we count both rescues and regressions relative to the original choice. Uncertainty is estimated by resampling layouts with both branches kept together. Success is plotted against the number of calibration executions, counting both arms of each trial. A method that helps only on the outcome-discordant subset can still lose overall if it rejects good actions elsewhere.

\section{Preliminary measurements}

\begin{figure}[!ht]
\centering
\setlength{\unitlength}{1pt}
\begin{picture}(335,88)
\put(87,81){\small Task score (points)}
\multiput(88,15)(44,0){6}{\color[gray]{0.85}\line(0,1){58}}
\put(0,62){\small GPT-6-Astra}
\put(0,42){\small WorldScape R$^2$SI}
\put(0,22){\small HandoffSelect}
\put(88,61){\color[RGB]{105,120,134}\rule{13.2pt}{9pt}}
\put(88,41){\color[RGB]{105,120,134}\rule{37.4pt}{9pt}}
\put(88,21){\color[RGB]{0,102,96}\rule{133.1pt}{9pt}}
\put(106,62){\small 6}
\put(131,42){\small 17}
\put(227,22){\small\bfseries 60.5}
\put(88,15){\line(1,0){220}}
\put(88,4){\makebox(0,0){\footnotesize 0}}
\put(132,4){\makebox(0,0){\footnotesize 20}}
\put(176,4){\makebox(0,0){\footnotesize 40}}
\put(220,4){\makebox(0,0){\footnotesize 60}}
\put(264,4){\makebox(0,0){\footnotesize 80}}
\put(308,4){\makebox(0,0){\footnotesize 100}}
\end{picture}
\caption{Scores on the egg-holder task. The two baseline scores come from the R$^2$SI project snapshot of October 17, 2026~\cite{taskdata}. HandoffSelect averaged 60.5 points across ten layouts using RGB-D observations and online world-model selection among candidate skills. R$^2$SI uses RGB and proprioception. Layouts, seeds and step budgets were not matched across evaluations.}
\label{fig:egg-score}
\end{figure}
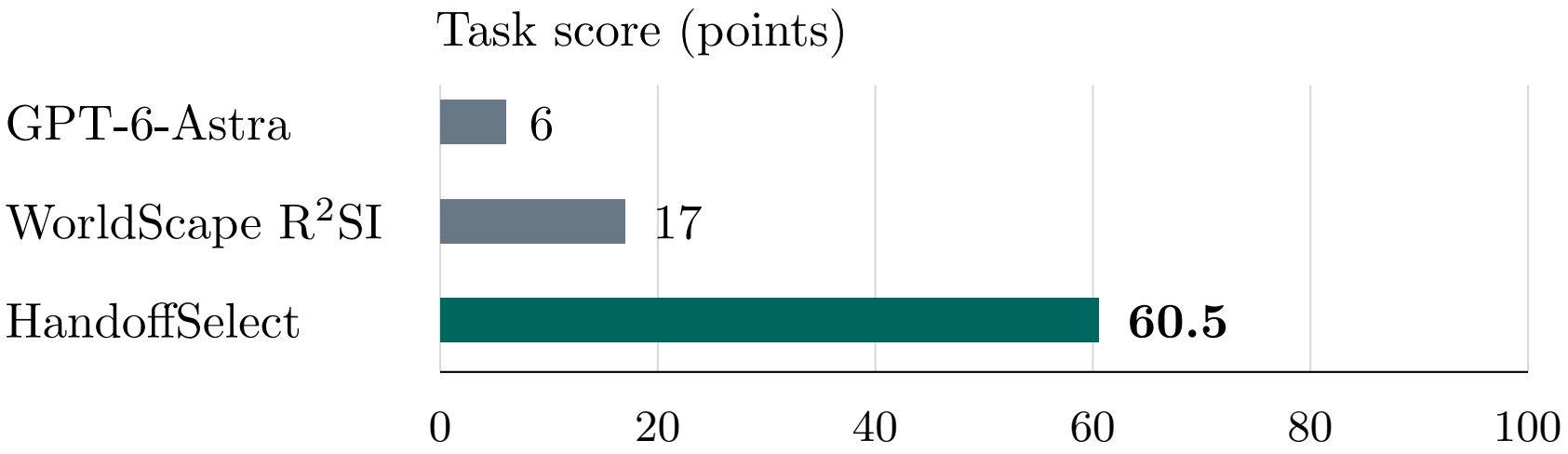

Figure~\ref{fig:egg-score} shows the task scores reported for the RoboDojo \texttt{fill\_egg\_holder} task.

Separately, we trained a hazard-prediction decoder with a RoboJEPA encoder and compared its original dual-task head with a head focused on lid contact. We counted warnings issued before the lid moved and false alarms on background windows (Table~\ref{tab:hazard}). The contact-focused head raised the early warning count from 15 to 18 out of 20 windows, and average precision (AP) rose by 0.047, but it also flagged 15 additional background windows. These measurements concern warning windows only; whether a warning helps select a better skill requires executing the alternative action.

\begin{table}[htbp]
\centering
\caption{Window-level hazard prediction with a RoboJEPA decoder. Warnings are counted before the lid moves; false alarms are counted on background windows.}
\label{tab:hazard}
\begin{tabular}{lrr}
\hline
Window-level measure & Dual-task & Contact-focused\\
\hline
Warning before lid motion & 15/20 & 18/20\\
Background false alarms & 85/347 (24.5\%) & 100/347 (28.8\%)\\
Average precision & 0.141 & 0.188\\
\hline
\end{tabular}
\end{table}
\section{Conclusion and limitations}
We evaluated HandoffSelect only on the simulated egg-holder task. Across ten layouts it averaged 60.5 points, against published scores of 6 for GPT-6-Astra and 17 for WorldScape R$^2$SI, both obtained under different evaluation settings. Layouts, seeds, and step budgets were not matched across the three evaluations. We plan to test whether the gap persists on other manipulation tasks.

\section*{LLM Usage Statement}
OpenAI Codex assisted with grammar correction and language polishing of the manuscript. The author designed the method, conducted the experiments, and verified all results and claims. Codex also assisted with drafting, translation into English, and figure preparation.

\end{document}